\documentclass[letterpaper,10pt,conference]{ieeeconf}
\ifdefined\pdfminorversion\pdfminorversion=7\fi 
\IEEEoverridecommandlockouts
\usepackage{amsmath,amsfonts,amssymb}
\usepackage{iftex}
\ifPDFTeX\else
  \usepackage{fontspec}
\fi
\usepackage{array}
\usepackage{booktabs}
\usepackage{multirow}
\usepackage{graphicx}
\usepackage{microtype}
\usepackage{tabularx}
\usepackage{xcolor}
\usepackage{cite}
\usepackage{xurl} 
\usepackage{textcomp}
\usepackage{stfloats}
\usepackage[bookmarks=true,hidelinks]{hyperref}

\newif\ifdraft
\draftfalse
\ifdraft
  
\else
  
\fi

\begin{document}
\raggedbottom 

\title{\LARGE \bf
PER: Learning Active Perception for Bimanual Manipulation\\
via Role and Viewpoint Prediction}

\hypersetup{pdftitle={PER: Learning Active Perception for Bimanual Manipulation via Role and Viewpoint Prediction},
  pdfauthor={Wenjiang Xu, Yanan Hao, Pengfei Yi, Yingjie Ma, Wanting Li}}
\definecolor{projectlink}{HTML}{006F70}
\author{Wenjiang Xu$^{1,2}$, Yanan Hao$^{1,2}$, Pengfei Yi$^{1,2}$, Yingjie Ma$^{1}$, and Wanting Li$^{1,*}$}

\makeatletter
\def\ps@preprint{%
  \def\@oddhead{}\def\@evenhead{}%
  \def\@oddfoot{\hfil\parbox{\textwidth}{\centering\footnotesize
        This work has been submitted to IEEE for possible publication.\\
        Copyright may be transferred without notice, after which this version may no longer be accessible.}\hfil}%
  \let\@evenfoot\@oddfoot}

\newcommand{\titleteaser}{%
\begin{minipage}{\textwidth}
\def\@captype{figure}%
\centering
\includegraphics[width=0.91\textwidth]{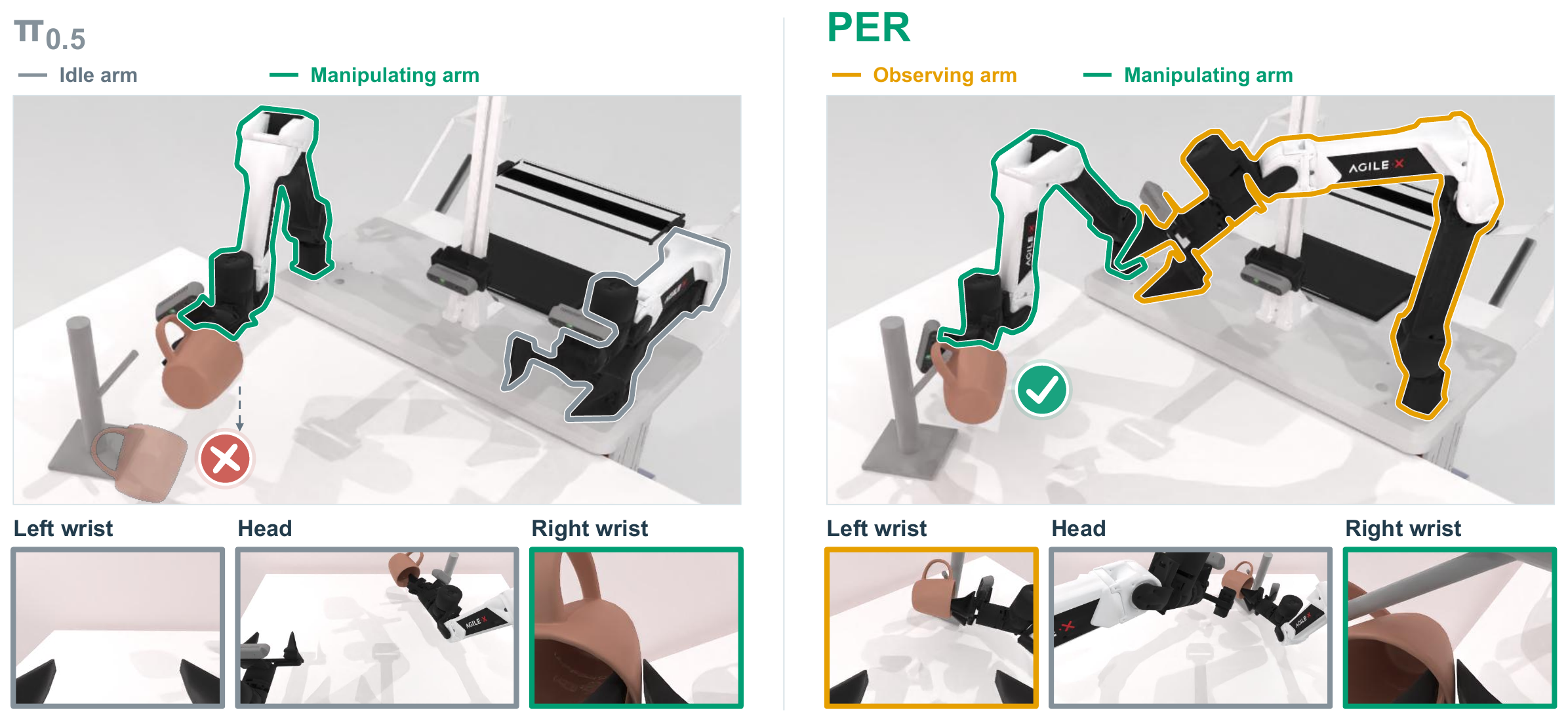}\par
\caption{\textbf{We propose PER, a bimanual VLA framework that coordinates active perception and manipulation.} In~Hang~Mug, $\pi_{0.5}$ (left) keeps the left arm idle. The right arm moves the mug toward the rack, but the tip lies outside its wrist camera's view and the handle misses the rack. PER (right) moves the left wrist camera to follow the right gripper. The resulting side view reveals the gap between the handle and the rack, helping the right arm guide the handle into place.}
\label{fig:teaser}
\end{minipage}%
\vspace{14pt}%
}

\twocolumn[{%
  \centering
  {\@title\par}
  \vspace{8pt}
  {\sublargesize\@author\par}
  \vspace{4pt}
  {\centering\small
    $^{1}$Institute of Automation, Chinese Academy of Sciences, Beijing, China\\
    $^{2}$School of Artificial Intelligence, University of Chinese Academy of Sciences, Beijing, China\\
    $^{*}$Corresponding author\qquad
    Project page: \href{https://hea1or.github.io/PER/}{\textcolor{projectlink}{https://hea1or.github.io/PER/}}\par}
  \vspace{7pt}
  \titleteaser
}]
\makeatother

\thispagestyle{preprint}
\setlength{\textfloatsep}{10pt plus 2pt minus 2pt}
\setlength{\dbltextfloatsep}{12pt plus 2pt minus 2pt}
\setlength{\abovecaptionskip}{4pt}

\begin{abstract}
Vision--language--action (VLA) policies predict robot actions from visual feedback and language instructions. On common bimanual robot platforms, task-relevant regions often occupy few pixels in the distant head-camera view. As the arms move, these regions can also become occluded or fall outside the wrist cameras' fields of view. We propose PER, a bimanual VLA framework that integrates active perception and manipulation. During single-arm manipulation, PER assigns the other arm to observation so that its wrist camera follows the manipulating gripper and provides close-up views of task-relevant regions, while both arms can manipulate together when the task requires it. A Perception Expert predicts each arm's role and five-dimensional relative viewpoint for each step of an action chunk, with the viewpoint specifying the observing camera's position and viewing direction relative to the manipulating gripper. Conditioned on these per-step role and viewpoint predictions, an Action Expert jointly generates both arms' trajectories. PER achieves the highest mean success rate in both simulation and real-world experiments. These results, together with our ablation studies, demonstrate the benefits of explicitly modeling arm roles and relative viewpoints for bimanual manipulation.
\end{abstract}

\section{Introduction}
Vision--language--action (VLA) models support a wide range of manipulation tasks across environments by predicting robot actions from language instructions and visual observations~\cite{openx,openvla,pi0}. Camera images are the policy's primary source of real-time information about the workspace. On a typical bimanual robot platform, the head camera sees both grippers and the target, but the distance to the workspace leaves few pixels to resolve the details of their interaction. Wrist cameras move with the end effectors and provide closer views, yet a grasped object can block the view, and arm motion can carry the target out of frame. Fig.~\ref{fig:teaser} (left) illustrates this problem for a $\pi_{0.5}$ policy~\cite{pi05} trained on demonstrations in which the right arm hangs the mug while the left arm remains at its home pose. As the right arm approaches the mug rack, the mug fills roughly half its wrist image and the part of the rack that the handle must pass over lies outside the frame. The left wrist faces an empty patch of table. The handle and rack are both visible from the head camera, but its distance and viewing angle make their relative pose difficult to judge. In this rollout, the handle passes beside the rack.

Changing the viewpoint can reveal details that are missing from the current images. In active perception, the robot chooses where to look to obtain the information it needs~\cite{bajcsy1988active}. For example, ActiveVLA and TVVE render task-specific virtual views from 3D point clouds~\cite{activevla,tvve}. However, both methods rely on calibrated RGB-D observations, and incomplete point clouds caused by distance and occlusion can lead to missing or distorted task-relevant details. Some studies use movable camera mounts to observe the interaction directly from different angles. SaPaVe controls the pitch and yaw of its head camera, and ViA positions a camera with a six-degree-of-freedom robotic neck~\cite{sapave,via}. Both systems require dedicated camera hardware, which limits their applicability to bimanual platforms with a fixed head camera.

The wrist cameras already present on many bimanual platforms~\cite{aloha2,mobilealoha} offer another way to acquire a close-up. Manipulating a large object or coordinating the motion of two objects may require both arms, but many grasping, transport, and placement phases require only one. The other arm can then direct its wrist camera toward the manipulating gripper to reveal the details of contact and alignment (Fig.~\ref{fig:teaser}, right). ObAct selects an observing arm and optimizes its camera pose before the other arm begins manipulating~\cite{obact}. However, this assigns manipulation to one arm during execution. A policy must adapt each arm's role as a task shifts between single-arm and bimanual manipulation.

In their work on Multi-Agent Active Perception (MAAP), Chen et al.~\cite{maap} introduce Role-Aware Imitation Learning (RAIL), a controller that predicts each arm's role at every step and conditions action generation on these predictions. However, RAIL learns observing-arm motions directly in action space. Effective observation depends on the evolving spatial relationship between the wrist camera and the manipulation region, while the resulting visual feedback influences subsequent manipulation. Learning these coupled relationships implicitly from demonstrations may limit how effectively the policy coordinates viewpoint adjustments with manipulation and links task-relevant visual cues across views to bimanual actions.

We introduce PER, a bimanual VLA framework that coordinates active perception and manipulation by jointly generating both arms' motions from predicted roles and relative viewpoints. The Perception Expert predicts both arms' roles and five-dimensional viewpoints over an action chunk, using the manipulating gripper as a moving reference so the observing wrist camera can follow the interaction (Fig.~\ref{fig:method}). The Action Expert jointly predicts both arms' trajectories, conditioned on the roles and the viewpoint projected into each step's action features. As illustrated in Fig.~\ref{fig:teaser} (right), PER learns to position the left wrist camera to expose the gap between the mug handle and the rack. This visual feedback helps the right arm accurately align the handle and successfully hang the mug.

We evaluate PER on eight simulated and four real-world tasks encompassing diverse patterns of bimanual coordination. Depending on the task and its execution stage, either arm can observe its partner during manipulation, or both arms can manipulate simultaneously. Six of the twelve tasks involve role transitions, allowing us to evaluate PER's ability to adapt its observation and manipulation strategies as task requirements evolve.

Our main contributions are threefold.
\begin{itemize}
\item We define a five-dimensional viewpoint relative to the moving gripper. This representation guides wrist-camera tracking during data collection and serves as a prediction target during training.
\item We propose PER, a bimanual VLA framework with active perception. Its Action Expert jointly generates both arms' trajectories conditioned on the roles and relative viewpoints predicted by its Perception Expert.
\item {\samepage We show that PER achieves the highest mean success rate on both platforms. Ablation studies establish the contributions of individual components. We also analyze PER's action sensitivity to task-relevant visual cues and show consistent gains from cross-embodiment transfer.\par}
\end{itemize}

\section{Related Work}
\subsection{Bimanual Vision--Language--Action Policies}
Open X-Embodiment and DROID provide diverse demonstrations for general-purpose manipulation policies~\cite{openx,droid}. Diffusion Policy denoises continuous action sequences conditioned on images~\cite{diffusionpolicy}. OpenVLA decodes discrete action tokens sequentially~\cite{openvla}, while OpenVLA-OFT predicts continuous action chunks in parallel~\cite{openvlaoft}. The $\pi_0$ family combines a vision--language backbone with a flow-matching action expert~\cite{pi0,pi05}.

Bimanual manipulation requires the two grippers to coordinate their motions. TwinVLA connects two pretrained single-arm VLAs through joint attention~\cite{twinvla}. RAIL predicts each arm's role from shared visual and proprioceptive features~\cite{maap}. The predicted probabilities  weight the outputs of the manipulation and observation heads for each arm.

However, RAIL learns observing-arm tracking directly in action space, leaving the evolving spatial relationship between the observing camera and the manipulating gripper implicit in the predicted motions. PER explicitly models this relationship through relative viewpoint prediction. Conditioned on the predicted roles and relative viewpoints, the Action Expert jointly generates both arms' trajectories, enabling coordination between observation and manipulation.

\subsection{Active Perception for Manipulation}
ActiveVLA selects a view of a task-relevant region from a point cloud~\cite{activevla}, while TVVE learns to explore virtual viewpoints~\cite{tvve}. However, virtual views may not accurately depict regions occluded in all source images. Moving a physical camera can reveal these regions. ActiveUMI records human head and hand motions to teach robots where to look~\cite{activeumi}. SaPaVe controls camera pitch and yaw~\cite{sapave}, and ViA uses a six-DoF robotic neck~\cite{via}. Both require hardware modifications on bimanual platforms with a fixed head camera.

ObAct optimizes the pose of one wrist camera in a sparse-view 3D reconstruction to match a demonstrated view and reduce occlusion~\cite{obact}. However, the arms retain their assigned roles. RAIL allows the arms to exchange roles, but the desired viewpoint can change even with fixed roles. In RAIL's experiment, the observing wrist camera remains stationary as the right arm places a cube on a plate~\cite{maap}. Greater distances and oblique views can obscure interaction details. PER predicts arm roles and five-dimensional relative viewpoints to coordinate observation and manipulation. As the observing arm follows the manipulating gripper, it adjusts its relative viewpoint to maintain a close-up view of the interaction, providing task-relevant visual feedback that helps PER infer subsequent actions.

\section{Method}
\label{sec:method}
\begin{figure*}[!t]
\centering
\includegraphics[width=0.90\textwidth,trim=0 6bp 0 15bp,clip]{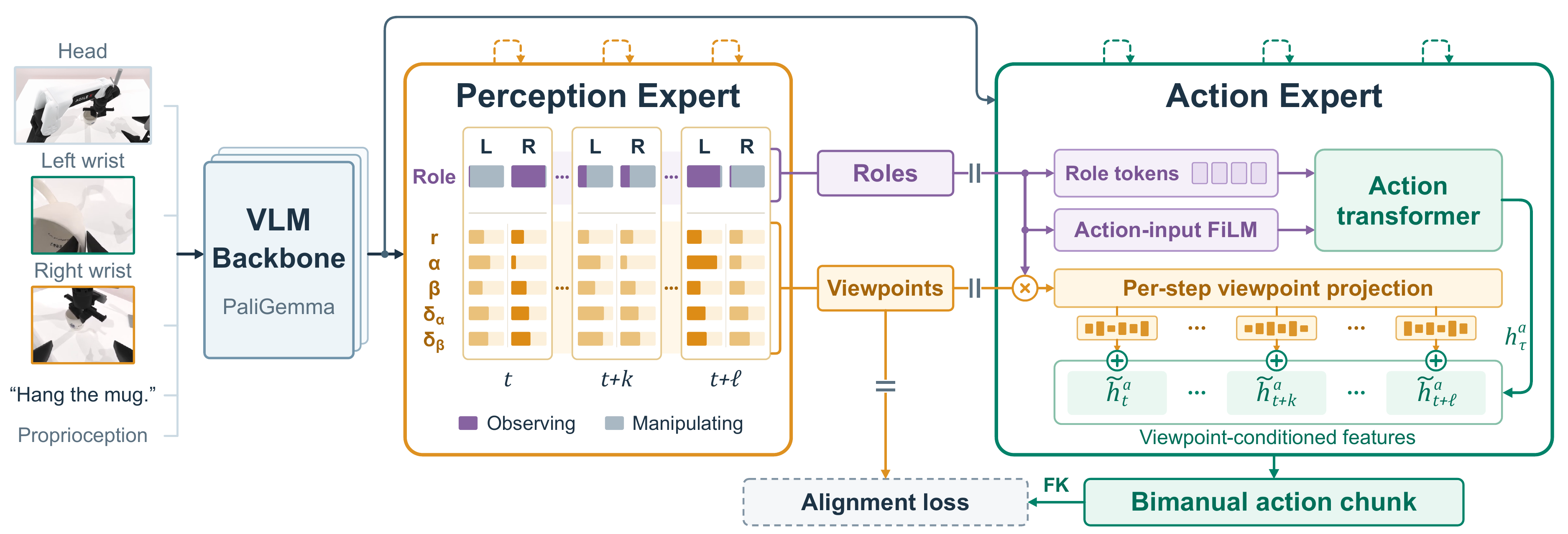}
\caption{\textbf{Overview of PER.} At each step, the Perception Expert predicts an observation score (purple) and a five-dimensional relative viewpoint (orange) for each arm (\hyperref[sec:roles_viewpoints]{\mbox{Sec.~\ref*{sec:roles_viewpoints}}}). The right arm observes at $t$, both arms manipulate at $t+k$, and the left arm observes at $t+\ell$. The Action Expert uses role tokens and FiLM to condition both arms' motions on their roles. It adds the projected, role-weighted viewpoints to the corresponding action features and jointly generates both trajectories (\hyperref[sec:joint_action_conditioning]{\mbox{Sec.~\ref*{sec:joint_action_conditioning}}}). During training, the alignment loss compares the predicted viewpoint with the one recovered from both trajectories via forward kinematics (FK) (\hyperref[sec:training_deployment]{\mbox{Sec.~\ref*{sec:training_deployment}}}). Double bars denote stop-gradient operations and dashed loops denote iterative denoising.}
\label{fig:method}
\end{figure*}

\subsection{Perception Expert}
\label{sec:roles_viewpoints}
Roles specify which arm observes, and relative viewpoints describe how its camera tracks the manipulating gripper. The Perception Expert jointly predicts role scores and relative viewpoints for both arms over the next $H=50$ steps.

The columns of $R_t\in[0,1]^{H\times2}$ give the left and right role scores. Near role switches, targets vary smoothly between 0 (manipulation) and 1 (observation). Either arm can switch roles within a chunk, and both can manipulate together.

\begin{figure}[!t]
\centering
\includegraphics[width=0.74\columnwidth,trim=0 4bp 0 11bp,clip]{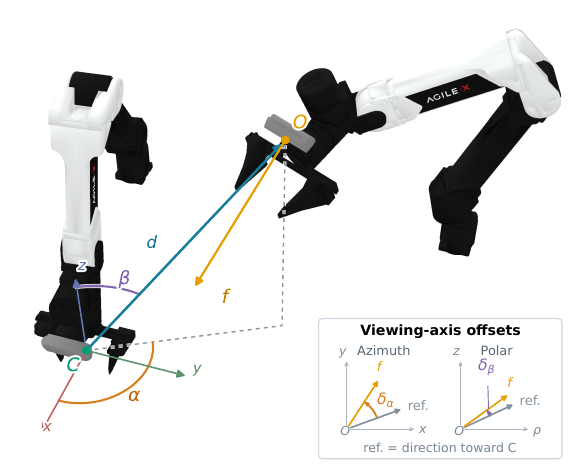}
\setlength{\abovecaptionskip}{2pt}\caption{\textbf{Relative viewpoint.} The vector $d$ points from the manipulating gripper center $C$ to the observing camera $O$. We measure $\beta$ from $+z$. The inset shows the offsets $\delta_\alpha$ and $\delta_\beta$ of the viewing axis $f$ from the direction toward $C$.}
\label{fig:geometry}
\end{figure}

For each arm $i\in\{l,r\}$, $P_t^i\in\mathbb R^{H\times5}$ stacks the viewpoints $p_{\tau i}=(r,\alpha,\beta,\delta_\alpha,\delta_\beta)$. When $i$ observes, we express the camera displacement $d=O-C$ and unit viewing direction $f$ in the manipulating arm's base frame, where $O$ is the camera reference point and $C$ the manipulating gripper center. For $v\ne0$, define azimuth $a(v)=\operatorname{atan2}(v_y,v_x)$ and polar angle $b(v)=\arccos(v_z/\|v\|)$. Then
\begin{equation}
\begin{aligned}
p_{\tau i}=\bigl(&\|d\|,a(d),b(d),\\
&\operatorname{wrap}[a(f)-a(-d)],b(f)-b(-d)\bigr).
\end{aligned}
\label{eq:view_geometry}
\end{equation}
The first three coordinates locate the camera relative to $C$. The last two measure angular offsets from the direction toward $C$ (Fig.~\ref{fig:geometry}). The camera stays level during collection, so we omit roll. We estimate $O$ and $f$ from end-effector poses and normalize each coordinate using training statistics.

A PaliGemma VLM backbone~\cite{pi05} encodes the head and wrist images $I_t^h,I_t^l,I_t^r$, proprioception $q_t$, and instruction $\ell$ as a shared context prefix $X_t=f_{\mathrm{VLM}}(I_t^h,I_t^l,I_t^r,q_t,\ell)$ (Fig.~\ref{fig:method}). Conditioned on $X_t$, the Perception Expert denoises $Y_t=[R_t,P_t^l,P_t^r]$ with its velocity field $v_p$, jointly predicting roles and viewpoints over the horizon.

\subsection{Action Expert}
\label{sec:joint_action_conditioning}
Conditioned on these predictions, the Action Expert generates a bimanual action chunk $A_t=[a_t,\ldots,a_{t+H-1}]$ over the same horizon. Each action comprises six joint commands and one gripper command per arm.

\paragraph{Bimanual action tokens}
The Action Expert denoises $A_t$ given $X_t$, roles, and viewpoints. Following $\pi_{0.5}$, we encode both arms' noisy actions at flow time $s_a$ in one token per step, $z_\tau=W_{\mathrm{in}}[a^l_\tau(s_a);a^r_\tau(s_a)]$. Self-attention across steps lets each arm's flow velocity depend on both trajectories, coordinating their motion and timing. Seven output channels per arm preserve arm identity.

\paragraph{Role conditioning} Four role tokens encode both arms' scores and normalized time at evenly spaced steps. The Action Expert attends to these tokens and uses each step's scores to modulate its input $z_\tau$ via FiLM,
\begin{equation}
z'_\tau=(1+\gamma(R^c_\tau))\odot z_\tau+\beta(R^c_\tau),
\label{eq:role_film}
\end{equation}
where $\gamma$ and $\beta$ are learned, bounded scale and shift vectors. The training schedule selects the conditions marked by $c$.

\paragraph{Viewpoint conditioning}
Given observation scores $R^c_\tau=(\rho_{\tau l},\rho_{\tau r})$, the adapter concatenates the two score-weighted viewpoints as $w_\tau=[\rho_{\tau l}p^c_{\tau l};\rho_{\tau r}p^c_{\tau r}]$. It projects $w_\tau$ into the action feature space and adds it to the transformer output $h^a_\tau$ at the same step to give
\begin{equation}
\tilde h^a_\tau=h^a_\tau+\lambda_v m_\tau\Psi(w_\tau).
\label{eq:aligned_condition}
\end{equation}
Here $\Psi$ is a learned projection and $\lambda_v$ a learned sigmoid gate. The mask $m_\tau$ equals one if either score is positive and zero otherwise. At inference, each score continuously weights its arm's viewpoint. Role-token attention spans the chunk, while the viewpoint initially affects only the corresponding action feature. Both arms' velocities are decoded from that feature, so the viewpoint can affect both commands. In subsequent flow iterations, self-attention can propagate this influence across timesteps as the expert processes the updated trajectory.

\subsection{Training and Deployment}
\label{sec:training_deployment}
\paragraph{Flow-matching supervision}
Each expert independently samples noise $\epsilon\sim\mathcal N(0,I)$ and flow time $s$ to form $U(s)=(1-s)U+s\epsilon$ from its target $U$. Omitting the conditioning inputs to the velocity field $v$, the loss is
\begin{equation}
\mathcal L_{\mathrm{FM}}(v,U,M)=
\mathbb E\bigl[\operatorname{MSE}_{M}(v(U(s),s)-(\epsilon-U))\bigr].
\label{eq:joint_flow_loss}
\end{equation}
$\operatorname{MSE}_M$ averages over valid channels and $\mathbb E$ over steps and samples. For $Y_t$, we supervise both role scores at annotated steps ($\mathcal L_r$). Binary role labels restrict viewpoint supervision ($\mathcal L_p$) to the observing arm. For $A_t$, we supervise both arms' joint and gripper commands ($\mathcal L_a$).

\paragraph{Viewpoint alignment}
At flow times $s_p$ and $s_a$, we obtain one-step estimates $\tilde Y^0=Y(s_p)-s_p v_p$ and $\tilde A^0=A(s_a)-s_a v_a$. We clip role scores to $[0,1]$. After inverse normalization, differentiable forward kinematics (FK) and Eq.~\eqref{eq:view_geometry} recover the gripper-relative viewpoint $F_o(\tilde a^0_\tau)$ from both arms' predicted joint configurations. We align it with the Perception Expert's prediction $\tilde p^0_{\tau o}$.
\begin{equation}
\begin{aligned}
e_\tau &= \Delta_{\mathrm{sph}}\!\left(F_o(\tilde a^0_\tau),
                  \operatorname{sg}(\tilde p^0_{\tau o})\right),\\
\mathcal L_{\mathrm{align}} &=
    \mathbb E\!\left[m_\tau^{\mathrm{obs}}\operatorname{Huber}(e_\tau)\right].
\end{aligned}
\label{eq:view_alignment}
\end{equation}
Here $\Delta_{\mathrm{sph}}$ wraps angular residuals and rescales distance and angle errors. We average Huber penalties across coordinates. The mask $m_\tau^{\mathrm{obs}}$ selects valid steps with exactly one annotated observing arm $o$. The stop-gradient operator $\operatorname{sg}$ fixes the predicted viewpoint as the target. The action loss supervises each arm's joint commands. Through FK, the alignment loss also constrains where the observing camera points and how it moves relative to the manipulating gripper.

The full training objective is
\begin{equation}
\mathcal L=\mathcal L_a+\mathcal L_p+0.05\mathcal L_r+
            \lambda_{\mathrm{align}}\mathcal L_{\mathrm{align}}.
\label{eq:joint_loss}
\end{equation}

\paragraph{Training schedule and inference}
In the main experiments on both platforms, the Action Expert uses ground-truth roles and viewpoints for the first 15k of 20k updates per task. For the final 5k, we switch to detached predictions $\tilde Y^0$ and enable the alignment loss ($\lambda_{\mathrm{align}}=0.05$).

At deployment, the Perception Expert predicts roles and viewpoints from $X_t$. The Action Expert uses these predictions and $X_t$ to generate the bimanual action chunk sent to the robot. Each expert takes ten denoising steps.

\section{Experiments}
\label{sec:experiments}
We first describe our experimental setup~(\hyperref[sec:experimental_setup]{\mbox{Sec.~\ref*{sec:experimental_setup}}}) and then answer three questions. \emph{(1) How does PER compare with the baselines in simulation and the real world}~(\hyperref[sec:main_results]{\mbox{Sec.~\ref*{sec:main_results}}})? \emph{(2) Which design choices contribute to PER's performance}~(\hyperref[sec:ablation]{\mbox{Sec.~\ref*{sec:ablation}}})? \emph{(3) How well does PER learn to link task-relevant visual cues to actions, and how well does it transfer across embodiments}~(\hyperref[sec:learned_behavior]{\mbox{Sec.~\ref*{sec:learned_behavior}}})?

\subsection{Experimental Setup}
\label{sec:experimental_setup}
\subsubsection{Tasks and evaluation}
Each required role change starts a new stage. In RoboTwin~2.0~\cite{robotwin2} (ALOHA-AgileX, ARX5 arms, Table~\ref{tab:sim_main}), Beat Block with Hammer, Click Bell, Move Stapler to Pad, Stamp Seal, and Turn Switch have one stage. Hang Mug and Handover Microphone have two, as does Place Bread in Basket when bread lies on both sides.

\begin{figure}[!t]
\centering
\includegraphics[width=0.685\columnwidth,trim=0 5bp 0 4bp,clip]{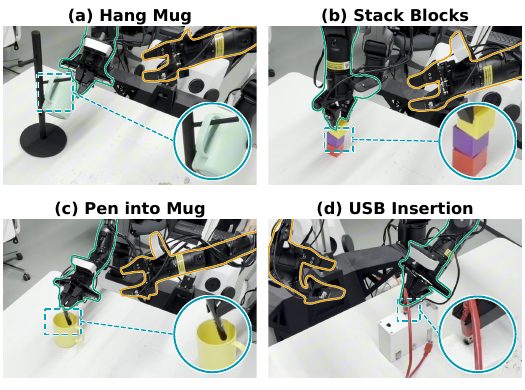}
\setlength{\abovecaptionskip}{2pt}\caption{\textbf{Real-world tasks.} The manipulating arm (green) holds the object while the observing arm (orange) provides a close-up. Insets magnify the alignment regions outlined in cyan.}
\label{fig:real_sequences}
\vspace{-3pt}
\end{figure}

On our real ALOHA-style robot with two Piper arms (Table~\ref{tab:real_main} and Fig.~\ref{fig:real_sequences}), Pen into Mug has one stage, Hang Mug and Stack Blocks have two, and USB Insertion has three.

Clean trials use scenes and object placements drawn from the training distribution. In Randomized trials, we add distractors on both platforms and vary the lighting only in simulation. We match resets, time limits, success criteria, and simulation seeds across policies. We weight tasks equally, with 100 trials per policy, task, and setting.

\begin{table*}[!t]
\caption{RoboTwin success rates (\%), Clean / Randomized. The mean gives each task equal weight. +obs denotes cooperative observation during demonstrations. Bold indicates the best results, including ties.}
\label{tab:sim_main}
\centering
\small
\setlength{\tabcolsep}{2.0pt}
\renewcommand{\arraystretch}{1.13}
\newcommand{\simvalue}[2]{\makebox[1.6em][r]{#1}\,\textcolor{black!50}{/}\,\makebox[1.6em][l]{#2}}
\newcommand{\simmean}[2]{\makebox[2.65em][r]{#1}\,\textcolor{black!50}{/}\,\makebox[2.65em][l]{#2}}
\begin{tabular*}{\textwidth}{@{\extracolsep{\fill}}l*{9}{c}@{}}
\toprule
Policy & Hammer & Bell & Handover & Mug & Stapler & Bread & Seal & Switch & Mean\\
\midrule
OpenVLA-OFT & \simvalue{14}{5} & \simvalue{\textbf{100}}{\textbf{57}} & \simvalue{99}{31} & \simvalue{25}{13} & \simvalue{15}{0} & \simvalue{\textbf{48}}{17} & \simvalue{8}{0} & \simvalue{75}{47} & \simmean{48.00}{21.25}\\
OpenVLA-OFT +obs & \simvalue{51}{16} & \simvalue{98}{29} & \simvalue{98}{50} & \simvalue{25}{11} & \simvalue{8}{0} & \simvalue{17}{8} & \simvalue{10}{0} & \simvalue{\textbf{82}}{8} & \simmean{48.63}{15.25}\\
\addlinespace[2pt]
$\pi_{0.5}$ & \simvalue{46}{11} & \simvalue{96}{23} & \simvalue{81}{38} & \simvalue{28}{20} & \simvalue{23}{5} & \simvalue{41}{20} & \simvalue{21}{2} & \simvalue{58}{39} & \simmean{49.25}{19.75}\\
$\pi_{0.5}$ +obs & \simvalue{65}{10} & \simvalue{95}{22} & \simvalue{88}{38} & \simvalue{\textbf{38}}{22} & \simvalue{18}{2} & \simvalue{40}{19} & \simvalue{22}{3} & \simvalue{55}{36} & \simmean{52.63}{19.00}\\
\addlinespace[2pt]
TwinVLA & \simvalue{48}{4} & \simvalue{55}{6} & \simvalue{\textbf{100}}{7} & \simvalue{36}{0} & \simvalue{6}{0} & \simvalue{12}{1} & \simvalue{17}{0} & \simvalue{43}{15} & \simmean{39.63}{4.13}\\
TwinVLA +obs & \simvalue{56}{8} & \simvalue{74}{3} & \simvalue{99}{4} & \simvalue{23}{0} & \simvalue{12}{0} & \simvalue{22}{1} & \simvalue{8}{0} & \simvalue{62}{15} & \simmean{44.50}{3.88}\\
\addlinespace[2pt]
RAIL +obs & \simvalue{77}{\textbf{21}} & \simvalue{93}{41} & \simvalue{84}{59} & \simvalue{25}{24} & \simvalue{\textbf{36}}{\textbf{11}} & \simvalue{43}{17} & \simvalue{22}{8} & \simvalue{61}{\textbf{53}} & \simmean{55.13}{29.25}\\
\midrule
\textbf{PER +obs} & \simvalue{\textbf{92}}{17} & \simvalue{98}{41} & \simvalue{91}{\textbf{75}} & \simvalue{36}{\textbf{26}} & \simvalue{23}{10} & \simvalue{33}{\textbf{22}} & \simvalue{\textbf{23}}{\textbf{10}} & \simvalue{63}{52} & \simmean{\textbf{57.38}}{\textbf{31.63}}\\
\bottomrule
\end{tabular*}
\end{table*}

\subsubsection{Demonstrations}
For each task on each platform, we collect 100 manipulation-only demonstrations (no suffix) and 100 with cooperative wrist observation (\textbf{+obs}), paired by seed. During single-arm manipulation, the free arm returns home in manipulation-only demonstrations and follows the manipulating gripper for a close-up view in +obs demonstrations. Both sets allow simultaneous manipulation.

During +obs collection, we preset a gripper-relative viewpoint. If inverse kinematics (IK) fails, we sample nearby values of all five coordinates and select the closest feasible viewpoint. In simulation, each pair shares a manipulation plan. For +obs, both arms execute their plans together. At each step, we recompute the angular offsets $\delta_\alpha$ and $\delta_\beta$ to keep the observing wrist camera aimed at the midpoint between the manipulating gripper and the target. On hardware, one operator matches manipulation paths and speeds as closely as possible within each pair. The observing arm's IK controller averages 11.4\,ms per update, including feasibility checks.

\subsubsection{Baselines and training}
To assess the effect of cooperative observation, we train OpenVLA-OFT~\cite{openvlaoft}, $\pi_{0.5}$~\cite{pi05}, and TwinVLA~\cite{twinvla} separately on manipulation-only and +obs demonstrations. We train RAIL~\cite{maap} and PER, both designed for active perception, on the same +obs demonstrations to compare how well they coordinate observation and manipulation.

We replace RAIL's ResNet-18 and ACT with the same VLM as PER and two flow-matching experts, using PER's expert size, normalization, and prediction horizon. The Role Expert predicts each arm's role at every step. A shared Action Expert processes both arms' queries jointly at each denoising step. Each arm's role probabilities weight the outputs of the manipulation and observation heads. We use ground-truth roles for 15k updates and predicted probabilities for the final 5k, when the action loss also updates the role predictor.

In the main experiments, we train each policy for 20k updates per task with the same instruction, images from a head camera and both wrist cameras, and proprioception. On hardware, we synchronize images, joint states, and role labels at 30\,Hz and execute each chunk at this rate before replanning.

\subsection{Main Results in Simulation and on Hardware}
\label{sec:main_results}

\begin{table}[!t]
\caption{Real-world success rates (\%), Clean / Randomized. The mean gives each task equal weight. Bold indicates the best results.}
\label{tab:real_main}
\centering
\footnotesize
\setlength{\tabcolsep}{2pt}
\renewcommand{\arraystretch}{1.12}
\begin{tabular*}{\columnwidth}{@{\extracolsep{\fill}}lccccc@{}}
\toprule
Policy & \shortstack{Hang\\Mug} & \shortstack{Stack\\Blocks} & \shortstack{Pen into\\Mug} & \shortstack{USB\\Insertion} & Mean\\
\midrule
OpenVLA-OFT & 13/4 & 55/34 & 48/20 & 10/3 & 31.50/15.25\\
OpenVLA-OFT +obs & 15/6 & 62/39 & 52/22 & 13/4 & 35.50/17.75\\
\addlinespace[2pt]
$\pi_{0.5}$ & 16/6 & 60/42 & 55/26 & 10/5 & 35.25/19.75\\
$\pi_{0.5}$ +obs & 21/12 & 68/\textbf{50} & 59/30 & 14/7 & 40.50/24.75\\
\addlinespace[2pt]
TwinVLA & 12/5 & 49/25 & 42/13 & 11/2 & 28.50/11.25\\
TwinVLA +obs & 14/4 & 56/29 & 45/15 & 10/2 & 31.25/12.50\\
\addlinespace[2pt]
RAIL +obs & 20/15 & 71/46 & 61/37 & 14/\textbf{8} & 41.50/26.50\\
\midrule
\textbf{PER +obs} & \textbf{22}/\textbf{17} & \textbf{76}/48 & \textbf{68}/\textbf{40} & \textbf{15}/7 & \textbf{45.25}/\textbf{28.00}\\
\bottomrule
\end{tabular*}
\end{table}

PER outperforms both widely used VLAs ($\pi_{0.5}$ and OpenVLA-OFT) and bimanual policies (TwinVLA and our adaptation of RAIL) in all four settings. In simulation (Table~\ref{tab:sim_main}), PER achieves mean success rates of 57.38\% in Clean trials and 31.63\% in Randomized trials. These rates exceed those of RAIL, the strongest baseline, by 2.25 and 2.38 percentage points, respectively. On the physical robot (Table~\ref{tab:real_main}), the corresponding rates are 45.25\% and 28.00\%, with gains of 3.75 and 1.50 percentage points over RAIL.

In Clean trials, OpenVLA-OFT, $\pi_{0.5}$, and TwinVLA all achieve higher mean success rates with +obs demonstrations than with manipulation-only demonstrations. The gains range from 0.63 to 4.88 percentage points in simulation and from 2.75 to 5.25 points on the physical robot. These results suggest that policies can benefit simply from adding cooperative wrist observation to the demonstrations.

In Randomized simulation trials, however, +obs reduces mean success by 6.00 percentage points for OpenVLA-OFT, 0.75 for $\pi_{0.5}$, and 0.25 for TwinVLA. Distractors absent from the training scenes may affect the manipulating arm's commands under either training regime. With +obs, the policy must also orient the observing wrist camera during single-arm manipulation. If distractors disrupt this motion, the camera may lose sight of the interaction, compromising subsequent actions.

In Randomized real-world trials, +obs still improves mean success by 2.50, 5.00, and 1.25 percentage points for OpenVLA-OFT, $\pi_{0.5}$, and TwinVLA, respectively. We hypothesize that the contrasting effects of +obs in randomized simulation and real-world trials arise partly from differences in the training environments. Real-world demonstrations already contain cluttered backgrounds, potentially reducing the policies' sensitivity to additional distractors. Under these conditions, the benefit of close-up observation may outweigh the additional difficulty of coordinating both arms.

When trained on the same +obs demonstrations, PER outperforms the three baselines on all eight tasks in Randomized simulation, and RAIL does so on seven. Both policies condition actions on predicted arm roles, suggesting that explicit role modeling helps coordinate observation and manipulation as scenes change. On the physical robot, PER achieves the highest success rates on all four Clean tasks and two Randomized tasks, Hang Mug and Pen into Mug. PER further outperforms RAIL on simulated Hang Mug and Handover Microphone, both of which require the arms to exchange roles. The gains are 11 and 7 percentage points in Clean trials and 2 and 16 points in Randomized trials, respectively.

\begin{figure}[!t]
\centering
\includegraphics[width=0.8\columnwidth,trim=0 8bp 0 2bp,clip]{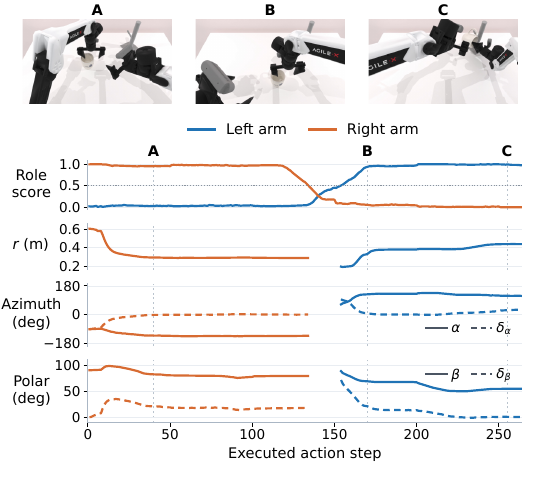}
\setlength{\abovecaptionskip}{1.5pt}\caption{\textbf{Role and viewpoint predictions in Hang Mug.} A--C link the head camera images to the predictions. The top panel shows each arm's role score. We plot viewpoints where this score exceeds 0.5. Solid and dashed angular curves show wrist position and viewing-axis offsets, respectively.}
\label{fig:role_geometry_trace}
\vspace{-3pt}
\end{figure}

Fig.~\ref{fig:role_geometry_trace} illustrates how PER adapts both arm roles and relative viewpoints as Hang Mug progresses. The right arm initially observes (A). After brief bimanual manipulation, the left arm takes over observation as the right carries the mug toward the rack (B--C). Although the left arm's observation score remains near one, its predicted radius increases from 0.33 to 0.44\,m, while its polar offset decreases from approximately $21^\circ$ to nearly zero. As in the demonstrations, less angular correction is needed to center the view on the gripper--rack midpoint as the gap narrows. These changes illustrate how the desired viewpoint can evolve even when arm roles remain unchanged. While RAIL learns the spatial relationship between the observing camera and the manipulating gripper implicitly through arm motions, PER explicitly predicts the relative viewpoint and conditions bimanual action generation on it. This may help PER coordinate viewpoint adjustments with the manipulating arm's motion and maintain a clear view of the alignment region.

\begin{table}[!t]
\caption{Model size, training time, and inference latency per 50-step action chunk. Shared parameters are counted once.}
\label{tab:inference_cost}
\centering
\footnotesize
\setlength{\tabcolsep}{3pt}
\renewcommand{\arraystretch}{1.00}
\begin{tabular*}{\columnwidth}{@{\extracolsep{\fill}}lrrr@{}}
\toprule
Policy & Params (B) & Training (h) & Latency (ms)\\
\midrule
$\pi_{0.5}$ +obs & 3.353 & 6.88 & 73.8\\
RAIL +obs & 3.782 & 7.49 & 92.1\\
PER +obs & 3.790 & 7.52 & 92.8\\
\bottomrule
\end{tabular*}
\end{table}

\phantomsection\label{sec:computational_cost}
\noindent\textit{Computational cost.} Table~\ref{tab:inference_cost} reports means over eight simulated and four real-world tasks. We measure training time from startup to the final checkpoint (20k updates on four 80\,GB A100s). Inference latency includes visual encoding and action sampling (RTX 4090, batch size one, BF16, ten steps per sampler). PER's parameter count and training time are comparable to RAIL's and slightly exceed those of $\pi_{0.5}$.

\subsection{Ablation Studies}
\label{sec:ablation}
Table~\ref{tab:ablation_main} groups the variants by conditioning, viewpoint representation and alignment, and execution strategy. We retrain the first five variants on identical +obs data. The two execution variants reuse each task's full PER checkpoint. Full PER outperforms all seven variants in both Clean and Randomized trials, highlighting the importance of these design choices.\looseness=-1
\begin{table}[!t]
\caption{PER ablations. Success rates (\%) averaged equally over Hammer, Hang Mug, and Handover in simulation and USB Insertion on hardware.}
\label{tab:ablation_main}
\centering
\small
\setlength{\tabcolsep}{3pt}
\renewcommand{\arraystretch}{1.12}
\begin{tabular*}{\columnwidth}{@{\extracolsep{\fill}}lrr@{}}
\toprule
Variant & Clean & Randomized\\
\midrule
No roles or viewpoints & 51.25 & 19.25\\
Roles only & 53.75 & 29.50\\
No role tokens or FiLM & 57.25 & 30.00\\
\midrule
XYZ + 6D & 57.50 & 29.50\\
No alignment loss & 50.75 & 28.75\\
\midrule
Role-gated replacement & 43.50 & 18.25\\
Role-weighted fusion & 42.00 & 21.75\\
\midrule
\textbf{PER (full)} & \textbf{58.50} & \textbf{31.25}\\
\bottomrule
\end{tabular*}
\end{table}

\subsubsection{Role and viewpoint conditioning}
The first row omits both roles and viewpoints. In the second row, we add role prediction and conditioning (\emph{Roles only}). Success rises from 51.25\% to 53.75\% in Clean trials and from 19.25\% to 29.50\% in Randomized trials. Full PER adds viewpoint prediction, conditioning, and alignment, gaining another 4.75 and 1.75 percentage points, respectively. These results indicate that explicitly modeling relative viewpoints provides additional benefits beyond role conditioning alone.

To isolate explicit role conditioning, we remove the role tokens and input FiLM from full PER but retain role prediction and role-weighted viewpoints. Success falls by 1.25 points in both settings, indicating that the Action Expert benefits from a direct role signal even when the viewpoint features already encode role scores.

\subsubsection{Viewpoint representation and alignment}
We replace our 5D relative viewpoint representation with a common alternative for training and inference. \emph{XYZ + 6D} uses relative Cartesian position and continuous 6D rotation~\cite{zhou2019rotation}. Success drops by 1.00 percentage point in Clean and 1.75 in Randomized. The 5D representation directly encodes viewing-axis deviations from the direction toward the manipulating gripper. This structure may simplify the relationship the policy must learn between gripper motion and camera orientation.\looseness=-1

\emph{No alignment loss} sets $\lambda_{\mathrm{align}}=0$ in Eq.~\eqref{eq:joint_loss} and retains both conditioning inputs and joint-action supervision. Clean and Randomized success are 7.75 and 2.50 points below full PER, respectively. These results demonstrate the benefit of viewpoint alignment for task execution. By penalizing discrepancies between predicted and action-derived viewpoints, the alignment loss encourages the Action Expert to preserve the intended view as the manipulating gripper moves.\looseness=-1

\subsubsection{Bimanual execution strategies}
\label{sec:execution_strategies}
Full PER executes the Action Expert's commands $u_{\tau i}^{\mathrm{AE}}$ directly for both arms. We test two alternatives using six-joint commands $u_{\tau i}^{\mathrm{IK}}$ from predicted viewpoints via IK. For each arm $i$ and step $\tau$, \emph{role-gated replacement} selects $u_{\tau i}^{\mathrm{IK}}$ if $\rho_{\tau i}>0.5$ and $u_{\tau i}^{\mathrm{AE}}$ otherwise. \emph{Role-weighted fusion} blends them using each arm's continuous score,
\[
u_{\tau i}=(1-\rho_{\tau i})u_{\tau i}^{\mathrm{AE}}+\rho_{\tau i}u_{\tau i}^{\mathrm{IK}},
\qquad i\in\{l,r\}.
\]

PER achieves the highest mean success rate of the three strategies in both settings (Table~\ref{tab:ablation_main}). Fusion shows the largest drop in Clean (16.50 percentage points) and replacement in Randomized (13.00 points). To help explain these gaps, we simulate role prediction errors and compare the resulting changes in predicted joint angles.

\begin{table}[!t]
\setlength{\abovecaptionskip}{1.5pt}\caption{Mean RMS change (rad) in the switching arm's six predicted joint angles relative to each strategy's unperturbed output.}
\label{tab:role_perturbation}
\centering
\footnotesize
\setlength{\tabcolsep}{2pt}
\renewcommand{\arraystretch}{1.10}
\begin{tabular*}{\columnwidth}{@{\extracolsep{\fill}}lcccc@{}}
\toprule
& \multicolumn{2}{c}{Temporal shift} & \multicolumn{2}{c}{Gaussian noise}\\
\cmidrule(lr){2-3}\cmidrule(lr){4-5}
Execution strategy & Hold & Switch & Hold & Switch\\
\midrule
Role-gated replacement & 0.0155 & 0.1744 & 0.0137 & 0.1189\\
Role-weighted fusion & 0.0301 & 0.0638 & 0.0425 & 0.0408\\
\textbf{PER (full)} & \textbf{0.0025} & \textbf{0.0025} & \textbf{0.0016} & \textbf{0.0013}\\
\bottomrule
\end{tabular*}
\end{table}

From 200 simulated Hang Mug and Handover training demonstrations, we extract 400 chunks, each centered on an annotated role switch. We perturb only the switching arm's scores at all 50 steps, keeping viewpoints and action sampling noise fixed. To simulate early or late switches, we shift the predicted score sequence by $\pm5$ steps. To model per-step score errors, we add independent Gaussian noise ($\sigma=0.1$, 20 trials per chunk) and clip scores to $[0,1]$. \emph{Switch} covers five steps on each side of the role change. \emph{Hold} averages the RMS changes in two stable windows of the same chunk (steps 1--10 and 39--48, indexed from zero).

PER is least sensitive in all four settings (Table~\ref{tab:role_perturbation}). During role switches, gated replacement yields the largest changes under temporal shifts (0.1744 vs.\ 0.0025\,rad for PER) and Gaussian noise (0.1189 vs.\ 0.0013\,rad). When roles are stable, fusion is most sensitive to shifts (0.0301 vs.\ 0.0025\,rad) and noise (0.0425 vs.\ 0.0016\,rad).

During stable roles, perturbations rarely change which action the gate selects, whereas even small score variations alter the contributions of both candidate actions in weighted fusion. Near role switches, however, perturbations are more likely to cross the gating threshold, causing the output to change by the full difference between the two candidates. Under Gaussian noise, the fraction of steps at which role scores crossed the threshold increased from 0.10\% during stable roles to 14.86\% around role switches. These results demonstrate that PER's action predictions are less sensitive to role perturbations than those of the two alternative execution strategies. This robustness is consistent with PER's use of role predictions as conditioning signals alongside visual, linguistic, and proprioceptive information.\looseness=-1

\subsection{Learned Behavior and Transfer}
\label{sec:learned_behavior}
To investigate the factors underlying PER's performance gains, we examine whether its actions exhibit greater sensitivity to task-relevant visual cues across camera views. We further evaluate whether PER benefits more from cross-embodiment pretraining than the baseline policies.

\subsubsection{Action Sensitivity Across Camera Views}
\label{sec:active_observation}
To localize action sensitivity, we blur individual patches on a $7\times7$ grid with sampling noise fixed. Across eight simulated tasks, we sample 12 frames from each of five seed-matched demonstrations per task (480 per policy). We use manipulation-only data for $\pi_{0.5}$ and identical frames for all +obs policies. For each manipulating arm, we measure changes in the next ten end-effector poses using $\|\Delta x\|^2+(0.1\Delta\theta)^2$ (meters, radians). Masks cover task objects and active gripper fingers. Within each view and trajectory, we weight patch responses by mask coverage and divide their sum by the total response. We average these fractions equally across demonstrations and tasks.\looseness=-1
\begin{table}[!t]
\caption{Share of each view's action response within task-relevant regions (\%), averaged equally across eight tasks. The auxiliary wrist observes with +obs and is otherwise idle.}
\label{tab:visual_grounding}
\centering
\small
\setlength{\tabcolsep}{3pt}
\renewcommand{\arraystretch}{1.05}
\begin{tabular*}{\columnwidth}{@{\extracolsep{\fill}}lrrr@{}}
\toprule
Policy & Head & Aux. wrist & Manip. wrist\\
\midrule
$\pi_{0.5}$ & 5.98 & 0.53 & 38.39\\
$\pi_{0.5}$ +obs & 5.33 & 11.13 & 41.48\\
RAIL +obs & 8.04 & 11.33 & 41.30\\
TwinVLA +obs & 3.56 & 11.37 & \textbf{42.60}\\
\midrule
PER +obs & \textbf{8.72} & \textbf{11.74} & 41.63\\
\bottomrule
\end{tabular*}
\end{table}

\begin{figure}[!t]
\centering
\vspace{-3pt}
\includegraphics[width=0.735\columnwidth,trim=16bp 5bp 3bp 13bp,clip]{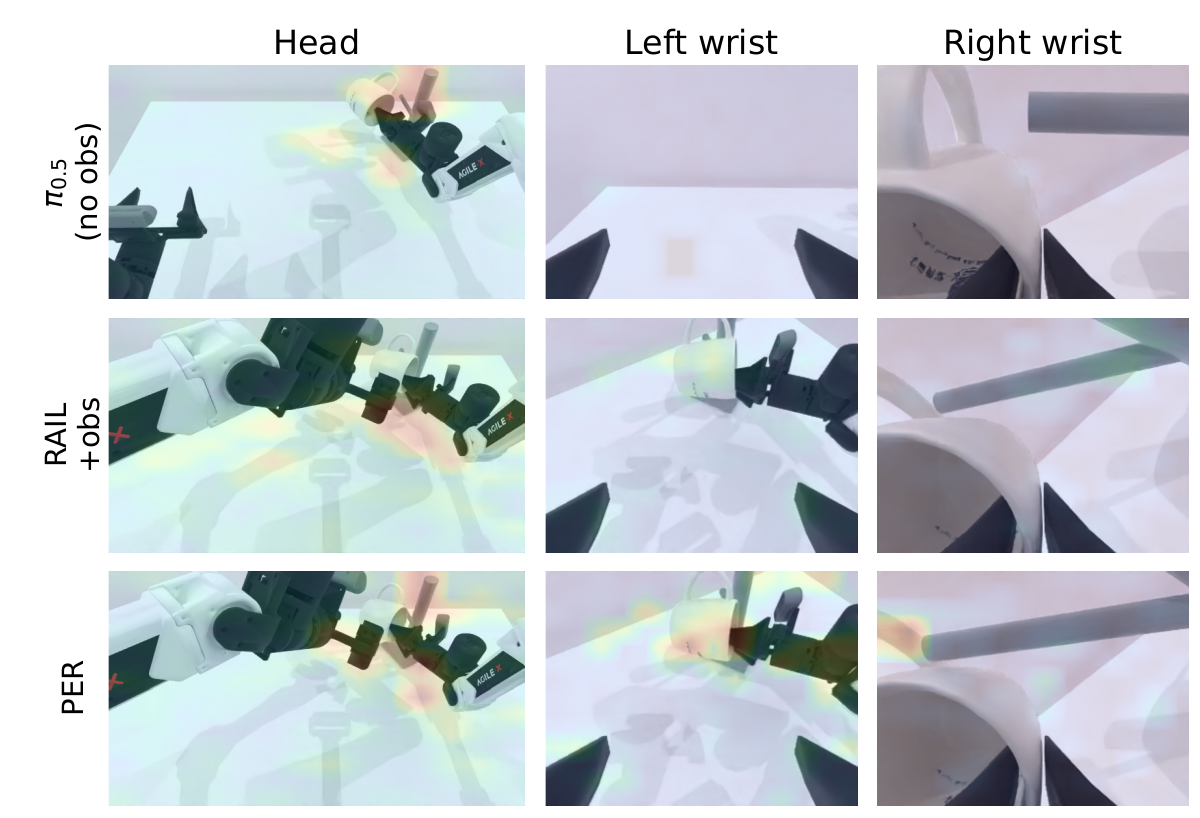}
\setlength{\abovecaptionskip}{1pt}\caption{\textbf{Action sensitivity as the mug handle approaches the rack.} Each row shows a policy's own rollout. Warmer colors indicate larger changes in manipulating-arm commands after patch blurring.}
\label{fig:visibility}
\vspace{-3.5pt}
\end{figure}

PER leads in both the observing wrist and head views, where task-relevant regions account for 11.74\% and 8.72\% of its action response, respectively (Table~\ref{tab:visual_grounding}). RAIL ranks second in the head view (8.04\%), and TwinVLA leads at the manipulating wrist (42.60\%). For $\pi_{0.5}$, the rise from 0.53\% (idle wrist) to 11.13\% (observing wrist) suggests that +obs helps the policy use one wrist's view to guide the other arm.\looseness=-1

We examine frames from Hang Mug as a case study (Fig.~\ref{fig:visibility}). We blur one patch at a time on a $14\times14$ grid and measure the mean squared change in the manipulating arm's next ten joint and gripper outputs. As the handle approaches the rack, all three policies respond strongly to the mug and rack in the head view. Only PER shows distinct peaks on the mug near the grasping fingers (observing wrist) and at the handle--rack gap (manipulating wrist).

Both PER and RAIL exhibit high sensitivity to task-relevant regions in the head view, where gripper--object relations provide important cues for role prediction. PER additionally learns to predict relative viewpoints using spatial cues from the observing wrist. Jointly conditioning bimanual actions on both predictions may encourage PER to learn stronger associations between task-relevant visual cues and arm motions across both views.\looseness=-1

\subsubsection{Cross-Embodiment Transfer}
\label{sec:transfer}
For simulated Hang Mug, we compare fine-tuning on dual Piper after 20k pretraining updates on ALOHA-AgileX with training directly on Piper (Piper-only). Both runs use 10k updates on Piper with nested sets of 10, 20, 30, 40, or 50 demonstrations. PER and RAIL switch to predicted conditions after 7.5k updates. At each budget, the paired runs share trajectories, normalization statistics, and 100 held-out trials per setting. 

\begin{figure}[!t]
\centering
\newcommand{\transferpanel}[1]{\includegraphics[clip,#1]{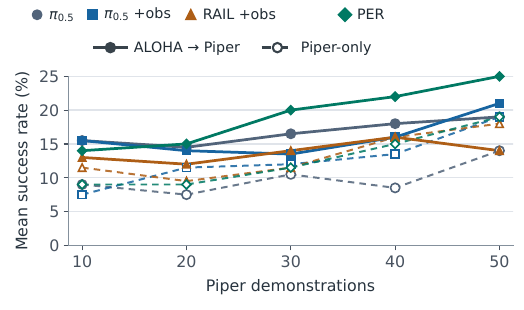}}
\makebox[\columnwidth][s]{%
  \transferpanel{scale=0.82,trim=14bp 137bp 118bp 2bp}\hspace{4bp}%
  \transferpanel{scale=0.82,trim=161bp 137bp 66bp 2bp}\hfill
  \transferpanel{scale=0.82,trim=44bp 121bp 72bp 18bp}%
}\par\nointerlineskip\vspace{2.5pt}
\transferpanel{width=0.79\columnwidth,trim=5bp 6bp 4bp 32.5bp}
\setlength{\abovecaptionskip}{1.5pt}\caption{\textbf{Cross-Embodiment Transfer.} Each point averages Clean and Randomized success rates on dual Piper. Solid lines show transfer from ALOHA-AgileX and dashed lines show Piper-only training.}
\label{fig:piper_transfer}
\vspace{-3pt}
\end{figure}

With ALOHA pretraining, PER's mean success rises monotonically from 14\% to 25\% (Fig.~\ref{fig:piper_transfer}). PER gains 5--8.5 percentage points over Piper-only training at every budget and leads the transferred policies from 20 demonstrations onward. For $\pi_{0.5}$ +obs, the gain falls from 8 points at 10 demonstrations to 1.5--2.5 points at larger budgets. For RAIL, pretraining yields no gain at 40 demonstrations and reduces success by 4 points at 50 (14\% versus 18\%).

PER consistently benefits from ALOHA pretraining at all five demonstration budgets. Although joint trajectories differ between ALOHA and Piper, arm roles and gripper-relative viewpoints may follow similar patterns across task stages. We hypothesize that these two signals provide a transferable representation of bimanual coordination.\looseness=-1

\section{Conclusion}
\begingroup
We presented PER, a bimanual VLA framework that coordinates active perception and manipulation by jointly generating both arms' trajectories conditioned on predicted roles and gripper-relative viewpoints. PER achieved the highest mean success rate in both simulation and real-world experiments. Ablation studies demonstrated the benefits of role and viewpoint conditioning and geometric alignment. PER also exhibited greater concentration of action sensitivity in task-relevant regions of the head and observing-wrist images. In cross-embodiment transfer, PER consistently benefited from pretraining across all demonstration budgets evaluated.\looseness=-1

Several limitations remain. PER incurs additional training and inference costs compared with $\pi_{0.5}$ +obs. Manually specified viewpoints during data collection may be suboptimal, and the observing arm may encounter obstacles or reachability constraints during execution. Future work could enable the observing arm to seek the most informative viewpoint in real time while avoiding obstacles.\looseness=-1\par
\endgroup

\bibliographystyle{IEEEtran}
\bibliography{references}
\end{document}